\PassOptionsToPackage{table}{xcolor}
\ifdefined\pdfminorversion\pdfminorversion=7\fi
\documentclass{article}
\usepackage[T1]{fontenc}
\usepackage[hyphens]{url}
\usepackage{graphicx}
\usepackage{amsmath,amssymb}
\usepackage{microtype}
\usepackage{booktabs}
\usepackage{tabularx}
\usepackage{float}
\usepackage[table]{xcolor}
\usepackage{hyperref}

\usepackage[preprint]{icml2027}
\usepackage{xspace}
\newcommand{\methodname}{\textsc{ELA}\xspace}

\definecolor{ELARow}{RGB}{232,242,252}
\icmltitlerunning{Grounding Radiology Reports through Test-Time Latent Adaptation}
\begin{document}
\twocolumn[
  \icmltitle{Grounding Radiology Reports through Test-Time Latent Adaptation}
  \icmlsetsymbol{equal}{*}
  \icmlsetsymbol{corr}{\dag}
  \begin{icmlauthorlist}
    \icmlauthor{Shengkun Yan}{equal,swe}
    \icmlauthor{Shu Luo}{equal,cs}
    \icmlauthor{Yingjun Du}{uva}
    \icmlauthor{Mengchen Qian}{swe}
    \\
    \icmlauthor{Xiaobing Pei}{swe}
    \icmlauthor{Cees G. M. Snoek}{uva}
    \icmlauthor{Fumin Guo}{corr,wnlo}
    \icmlauthor{Lianbo Guo}{corr,swe}
  \end{icmlauthorlist}
  \icmlaffiliation{swe}{School of Software Engineering, Huazhong University of Science and Technology, Wuhan, China}
  \icmlaffiliation{cs}{School of Computer Science and Technology, Huazhong University of Science and Technology, Wuhan, China}
  \icmlaffiliation{uva}{University of Amsterdam, Amsterdam, the Netherlands}
  \icmlaffiliation{wnlo}{Wuhan National Laboratory for Optoelectronics, Huazhong University of Science and Technology, Wuhan, China}
  \icmlcorrespondingauthor{Fumin Guo}{Fguo@hust.edu.cn}
  \icmlcorrespondingauthor{Lianbo Guo}{lbguo@hust.edu.cn}
  \icmlkeywords{Radiology Report Generation, Test-Time Adaptation, Latent Optimization}
  \vskip 0.3in
]
\printAffiliationsAndNotice{\icmlEqualContribution\textsuperscript{\dag}Corresponding authors }
\begin{abstract}
Generating factual radiology reports requires aligning clinical
statements with image evidence. A common approach allocates
additional test-time computation to sampling and reranking reports
from a frozen vision-language model. We identify a
\emph{coverage--quality gap} in this approach: larger candidate
pools recover more correct findings, yet these gains do not
reliably translate into more factual selected reports.
This observation motivates using evidence to guide the
candidate-generating distribution itself.
We introduce \emph{Evidence-grounded Latent Adaptation}
(\methodname), a test-time framework that optimizes a small,
study-specific latent state within a frozen model.
Feedback from frozen visual evidence models guides the update
by penalizing unsupported assertions and omitted findings.
The adapted state then conditions report generation, after which
a fixed evidence-based selector chooses the final report.
Adaptation requires neither reference reports nor backbone
parameter updates, and the latent state is discarded after
each study.
Experiments across multiple backbones and chest X-ray benchmarks
show consistent improvements in report factuality over greedy decoding.
Controlled analyses isolate gains from latent adaptation beyond
evidence-based selection and show that adapted candidate pools
can outperform larger pools from the fixed policy.
These findings support evidence-guided adaptation of the
generation distribution as a complementary direction for
test-time scaling in radiology reporting.
\end{abstract}
\begin{figure}[t]
    \centering
    \includegraphics[width=\linewidth]{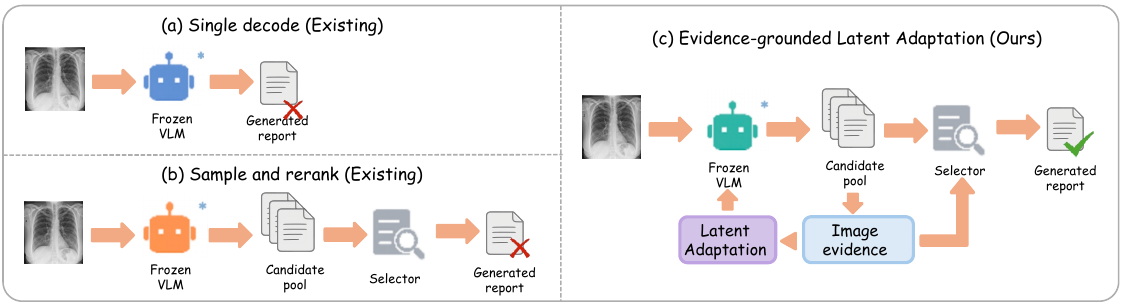}
    \caption{
    \textbf{Using evidence to guide generation and selection.}
    (a) Direct decoding produces a single report from a frozen VLM.
    (b) Fixed-policy sampling generates multiple reports and selects
    among completed candidates.
    (c) \methodname{} additionally uses image-derived evidence
    feedback to optimize a study-specific latent state.
    This state adjusts the distribution used to generate the final
    candidate pool, which is then evaluated by a fixed evidence-based
    selector. The backbone remains frozen throughout.
    }
    \label{fig:teaser}
\end{figure}

\section{Introduction}
\label{sec:introduction}

Radiology report generation requires translating visual observations
into clinically meaningful statements. A useful report must describe
findings supported by the images while avoiding unsupported claims
and clinically relevant omissions. Recent vision-language models
(VLMs) provide a flexible foundation for this task, combining image
understanding with fluent report generation
\citep{jin2023promptmrg,wang2023r2gengpt,bannur2024maira2}.
Yet fluency alone does not establish factuality: a plausible report
may overlook an abnormality or describe a finding that the images
do not support. Improving the alignment between generated statements
and image evidence therefore remains a central challenge,
particularly when adapting a pretrained model at deployment without
access to reference reports.

Test-time computation offers a way to improve reports from a frozen
VLM. Instead of relying on a single decode, sampling-and-selection
methods generate multiple candidates and rank them using uncertainty,
agreement, or external evidence
\citep{wang2025scuq,zhang2025drsl,ccs2026,prm2025,tgt2025}.
Sampling exposes alternative descriptions, while selection attempts
to identify the most reliable report among them. The effectiveness
of this approach depends on both the quality of the candidate pool
and the reliability of the selection signal. Agreement can favor
repeated errors, and even an image-informed selector remains
restricted to the reports already generated. When the generation
policy is fixed, evidence used for selection does not feed back
into the distribution that produces those reports.

Our analysis reveals a \emph{coverage--quality gap} in this setting:
enlarging the candidate pool recovers more correct findings without
reliably improving the factuality of the selected report.
Finding-level coverage aggregates information across candidates;
different reports may contain different correct observations,
alongside unsupported claims or omissions. Greater coverage
therefore need not yield a more factual individual report,
nor ensure that the selector identifies the best available one.
This motivates a complementary use of test-time computation:
allow evidence to guide the generation distribution before the
final candidate pool is formed.
Figure~\ref{fig:teaser} illustrates how evidence feedback can extend
sampling and selection with study-specific latent adaptation.

We introduce \emph{Evidence-grounded Latent Adaptation}
(\methodname), a framework that implements this principle through
a small, temporary latent state within a frozen VLM.
For each study, \methodname{} iteratively samples reports and uses
feedback from frozen visual evidence models to update only the
latent state. The feedback penalizes unsupported assertions and
omissions of evidence-supported findings, encouraging subsequent
reports to better reflect the study images.
The adapted state then conditions final candidate generation,
and a fixed evidence-based selector chooses the output.
Adaptation and selection thus act at different stages:
the former adjusts which reports are likely to be generated,
while the latter evaluates the resulting candidates.
The procedure requires neither reference reports nor backbone
parameter updates, and the latent state is reset for each study.

Experiments across general-purpose and medical VLMs on multiple
chest X-ray benchmarks show consistent improvements in report
factuality over greedy decoding.
Controlled comparisons establish that image-evidence selection
improves over clinical consensus on a shared candidate pool,
and that latent adaptation provides further gains over a matched
selection-only control.
On IU-XRAY, adapted final candidate pools also outperform larger
pools generated by the fixed policy.
Together with analyses of recovered findings and adaptation
components, these results support using visual evidence both
to assess completed reports and to guide study-specific changes
to the distribution from which they are generated.
\begin{figure*}[t]
    \centering
    \includegraphics[width=\linewidth]{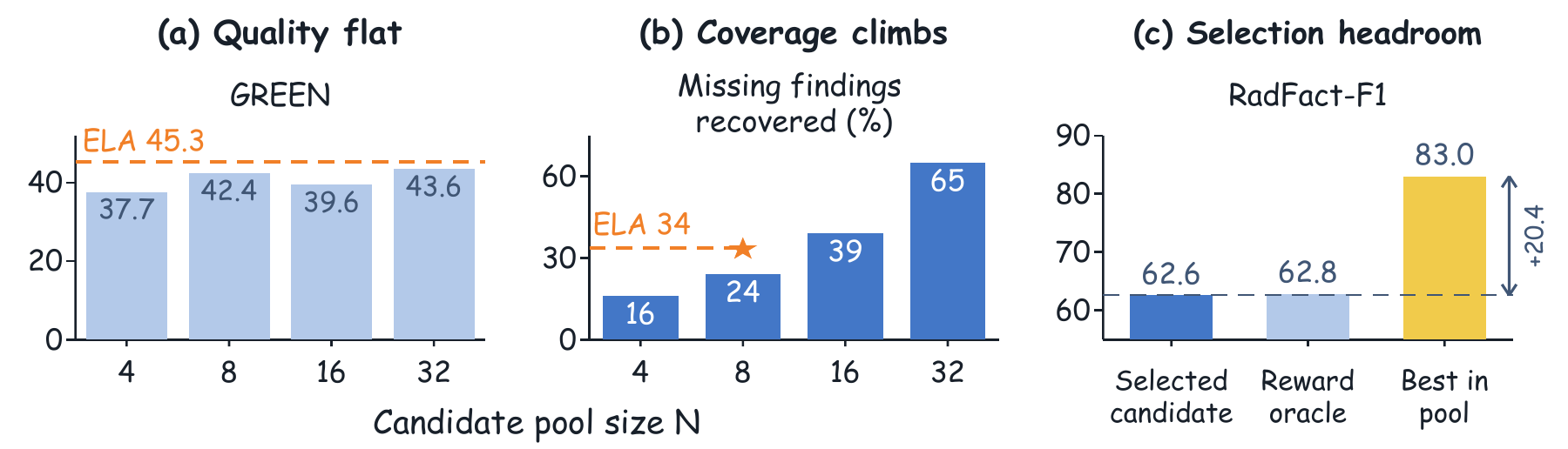}
    \caption{
    \textbf{Finding recovery and selected-report factuality measure
    different aspects of a candidate pool.}
    Candidate-pool diagnostics on IU-XRAY with Qwen2.5-VL-3B:
    (a) selected-report GREEN as the final pool grows;
    (b) recovery of reference findings absent from a designated
    no-update pool;
    (c) the within-pool selection audit, including the report selected
    by the evaluation metric itself.
    }
    \label{fig:fixed_policy_diagnostics}
    \label{fig:conceptual_comparison}
    \label{fig:selector_headroom}
\end{figure*}

\section{Related Work}
\label{sec:related}

\noindent\textbf{Radiology report generation and factual grounding.}
Radiology report generation has developed from encoder--decoder
architectures to models incorporating memory and structured medical
knowledge
\citep{jing2018automatic,chen2020generating,
zhang2020radiology,liu2021exploring}, and more recently to
LLM- and VLM-based systems
\citep{jin2023promptmrg,wang2023r2gengpt,lee2023llm}.
Within this progression, factual grounding has become an explicit
modeling objective.
MAIRA-2 associates generated findings with image locations
\citep{bannur2024maira2}, while retrieval-augmented approaches
incorporate exemplar reports and domain-specific supervision
\citep{zhang2025drsl}.
Preference optimization and reinforcement learning further align
generation with clinical objectives
\citep{xiao2025mpo,liu2025rrgdpo,zhu2025mmedpo,jing2025boxmedrl}.
These approaches establish the value of clinical structure and
evidence-aware learning during model development.
Our focus is adaptation at deployment: given a pretrained generator,
we use the current study's image evidence to optimize a temporary
latent state without reference reports or backbone updates.
The resulting adaptation is specific to that study and is discarded
after report generation.

\noindent\textbf{Test-time inference for radiology reporting.}
Additional inference-time computation can improve reporting through
reliability assessment, candidate selection, and structured reasoning.
Semantic consistency has been used to estimate report- and
sentence-level uncertainty and support abstention
\citep{wang2025scuq}.
Clinical Consensus Selection ranks sampled reports by agreement
within the candidate pool \citep{ccs2026}, while process reward
models assess sentence-level correctness and support report
filtering and best-of-$N$ selection \citep{prm2025}.
Beyond selecting completed reports, Thought Graph Traversal
structures organ-specific reasoning through prompting and extends
the generation process using reasoning budget forcing
\citep{tgt2025}.
Our work studies a further mechanism: optimizing a continuous
latent state using visual-evidence feedback before generating
the final candidate pool.
This mechanism complements candidate selection by adapting the
distribution on which selection operates.
Our coverage--quality analysis examines the distinction between
recovering correct findings somewhere in a pool and obtaining
a factual selected report.

\noindent\textbf{Test-time adaptation and latent optimization.}
Test-time adaptation learns from unlabeled inputs using objectives
such as entropy minimization and consistency across augmentations
\citep{wang2021tent,zhang2022memo}.
Continuous prompt and prefix tuning provide ways to condition
frozen models through a small set of learnable vectors
\citep{zhou2022coop,li2021prefix}.
Test-Time Prompt Tuning extends this principle to individual test
images by optimizing prompts through entropy minimization over
selected augmented views \citep{shu2022tpt}.
For language-model reasoning, TTRL derives reinforcement-learning
rewards from majority voting on unlabeled test data
\citep{zuo2025ttrl}.
Most closely related, Latent Thought Policy Optimization updates
instance-specific latent vectors through policy gradients while
keeping the language model frozen, using a confidence-based reward
from the model's own output distributions
\citep{ye2025latentthought}.
Our method shares the principle of instance-specific latent
optimization, but grounds its feedback in condition-level support
estimated from the study images by frozen evidence models. 
LTPO estimates latent updates from Gaussian probes; ELA differentiates complete-report log-probabilities weighted by group-relative rewards, with a KL anchor. 
The reward explicitly accounts for both unsupported assertions
and omitted findings, and the adapted generator is paired with
a fixed evidence-based selector.
This distinction is relevant to radiology reporting because
confidence or agreement alone does not establish whether a
clinical statement is supported by the patient's images.
\section{The Coverage--Quality Gap in Fixed-Policy Sampling}
\label{sec:analysis}

We examine what additional sampling contributes when the report generator
and selector are held fixed. For an image set $I$, let
$\mathcal{Y}_N$ denote a pool of $N$ reports produced by a frozen VLM
under a fixed generation protocol. The selector returns
$\hat y_N=\arg\max_{y\in\mathcal{Y}_N}S(y,I)$.
Two properties of this pipeline must be distinguished: whether a correct
finding appears anywhere in the pool, and whether the selected report is
factual as a whole. Our diagnostics use frozen Qwen2.5-VL-3B on IU-XRAY.
Reference reports are used only for retrospective analysis, never for
generation or selection.

\noindent\textbf{More recovered findings, limited gains in the selected report.}
\label{sec:analysis_scaling}
Sampling and selection already provide a substantial improvement over
greedy decoding: an $N=8$ pool raises GREEN from $24.54$ to $42.38$.
Increasing the pool to $N=32$ yields $43.62$, with non-monotonic scores
at intermediate pool sizes
(Fig.~\ref{fig:fixed_policy_diagnostics}a). 
Meanwhile, we ask whether a larger candidate pool recovers more missing findings than a new pool of the original size. Using positive and uncertain CheXbert labels excluding \emph{No Finding}, we identify $98$ reference findings absent from a designated $N=8$ no-update pool across $296$ studies. We then generated new fixed-policy pools, which recover $24\%$ of these findings at $N=8$ and $65\%$ at $N=32$ (Fig.~\ref{fig:fixed_policy_diagnostics}b). 
Recovery is computed over the same $98$ missing findings across all studies. Appendix~\ref{app:protocol} details this calculation and the separate candidate-generation runs used for panels (a) and (b).

\noindent\textbf{Coverage does not determine report quality.}
\label{sec:analysis_missing}
Pool-level recovery credits a finding whenever any candidate mentions it;
it does not penalize other errors in that candidate or require all
recovered findings to appear in a single report.
One candidate may mention an effusion and another an opacity, while
both contain additional unsupported statements. 
At $N=32$, each recovered finding appears in $2.7$ candidates on average, and $26$ of the $64$ recovered findings appear only once. Only 12 of the 64 have a candidate free of other unsupported assertions. Among nine studies with multiple recovered findings, one has a candidate containing all of them, and none does so without an unsupported assertion. A whole-report selector cannot combine correct findings scattered across different reports (Appendix~\ref{app:study_reward}). 
Consequently, greater recovery need not improve the factuality of the
selected report. We call the observed divergence between these readouts
the \emph{coverage--quality gap}.

\noindent\textbf{Selection leaves quality available in the pool.}
\label{sec:analysis_why}
On the audited adapted pools, the selected reports obtain $62.6$
RadFact-F1, while choosing each study's highest-RadFact-F1 candidate
yields $83.0$. This reference-based oracle quantifies the quality
available but unexploited by the current selector
(Fig.~\ref{fig:fixed_policy_diagnostics}c).

These diagnostics motivate using visual feedback to improve candidate
generation before selection. Section~\ref{sec:experiments} evaluates
this intervention with no-update and shuffled-reward controls.

\begin{figure*}[t]
    \centering
    \includegraphics[width=\linewidth]{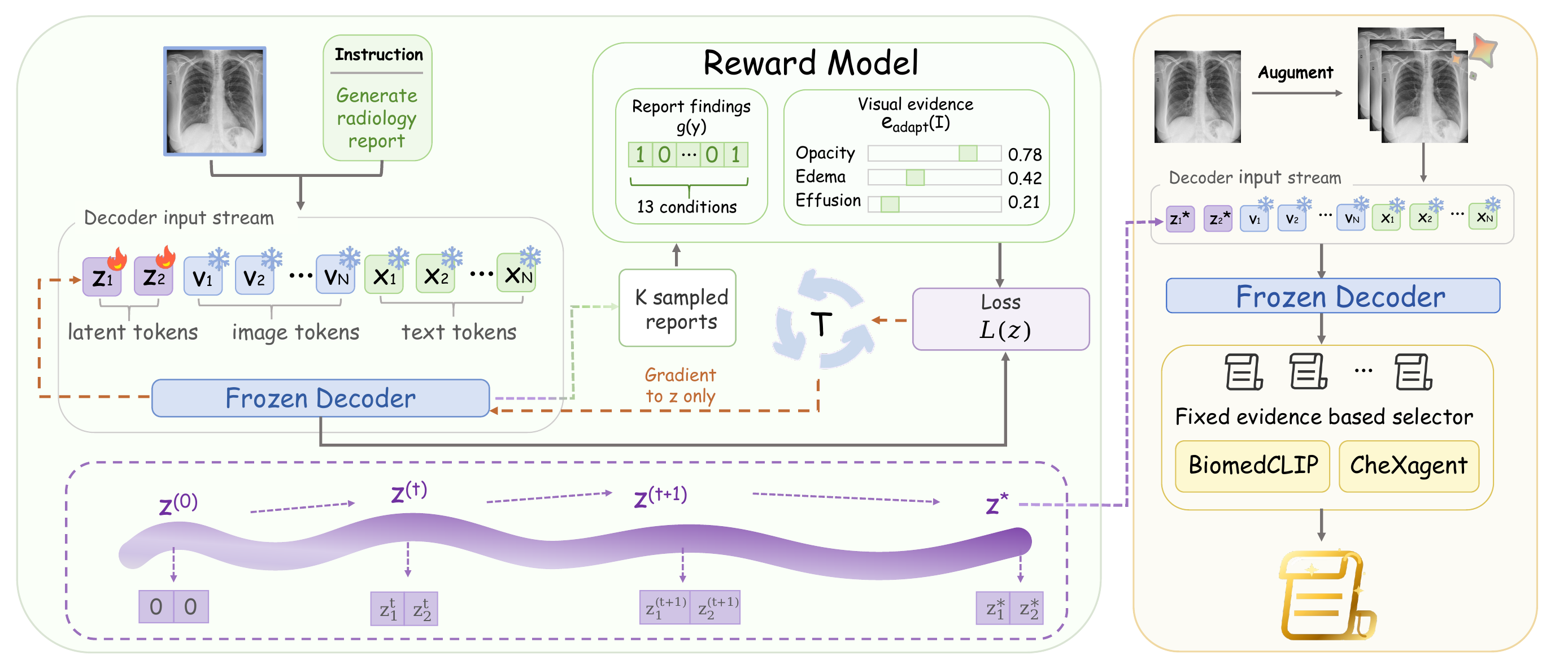}
    \caption{
    \textbf{Study-specific adaptation followed by report selection.}
    During adaptation, sampled reports are mapped to clinical findings
    and scored against frozen image-derived evidence. These scalar
    rewards guide updates to the latent state through the frozen
    generator's report log-probabilities; the evidence models are not
    differentiated through. After adaptation, the retained state
    conditions reports from the original and augmented images.
    A fixed evidence-based selector chooses the final report.
    Only the temporary latent vectors are optimized.
    }
    \label{fig:overview}
\end{figure*}

\section{\methodname: Evidence-Grounded Latent Adaptation}
\label{sec:method}

\methodname{} uses visual evidence twice: to guide a temporary change
to the report-generation distribution, and to select from the resulting
candidates. For each study, we initialize a small latent state, sample
reports, and update that state using evidence-based feedback.
The retained state conditions the final candidate pool and is discarded
after selection. The generator, report labeler, and visual evidence
models remain frozen throughout. Figure~\ref{fig:overview} summarizes
this procedure.

\subsection{A Study-Specific Latent State}
\label{sec:latent_state}

For a study with image set $I$, the frozen VLM defines a report policy
$\pi_\theta(y\mid I)$. We condition this policy on a learnable state $z$
to obtain $\pi_{\theta,z}(y\mid I)$.
The main configuration uses $m=2$ latent vectors at reserved positions
preceding the image tokens in one early decoder layer.
Writing $H_\ell$ for that layer's hidden states and $\mathcal P$ for
the reserved positions, the intervention is
\begin{equation}
    H_\ell[\mathcal P]\leftarrow H_\ell[\mathcal P]+z,
    \qquad z\in\mathbb R^{m\times d},
    \label{eq:latent_injection}
\end{equation}
where $d$ is the hidden dimension. We initialize $z=0$ for every study.
The matched no-update policy $\pi_{\theta,0}$ retains the same reserved
positions and decoder configuration. This control isolates latent
updates from changes introduced by inserting the reserved positions.
The multi-layer variants use a separate matrix $z_\ell$ at each
adapted layer.

\noindent\textbf{Conditioning report generation.}
The latent positions influence subsequent report tokens through
attention, providing continuous conditioning~\citep{li2021prefix}
that we optimize anew from each study's visual evidence.

\subsection{Learning from Visual Evidence}
\label{sec:grounding_reward}

\noindent\textbf{Feedback on assertions and omissions.}
Let $\mathcal C$ contain the $13$ clinical conditions excluding
\emph{No Finding}. A frozen CheXbert-style labeler maps a report to
binary indicators $g_c(y)$ of whether condition $c$ is asserted
\citep{smit2020combining}. 
Scores from frozen CheXagent and TorchXRayVision models \citep{chexagent2024,cohen2022torchxrayvision} are averaged to provide image-derived support scores $e_c^{\mathrm{adapt}}(I)\in[0,1]$.
These scores are model estimates, not reference labels. 
We compare each assertion with its estimated support using
\begin{equation}
\begin{aligned}
    R_{\mathrm{adapt}}(y,I)
    &=\frac{\sum_{c\in\mathcal C}w_c\,
        \tau\!\left(g_c(y),e_c^{\mathrm{adapt}}(I)\right)}
        {\sum_{c\in\mathcal C}w_c},\\
    \tau(g,e)
    &=\begin{cases}
        0, & g=1,\ e\geq 0.5,\\
        2e-1, & g=1,\ e<0.5,\\
        1-2e, & g=0.
    \end{cases}
\end{aligned}
\label{eq:asym_reward}
\end{equation}
The fixed weights $w_c=(\max(q_c,\epsilon_q))^{-\gamma}$ give more
weight to conditions with lower fixed priors $q_c$; their values
and the evidence protocol are given in Appendix~\ref{app:protocol}.

The default reward is the asymmetric reward $R_{\mathrm{adapt}}=R_{\mathrm{asym}}$. 
The score distinguishes two kinds of error. Reporting a condition
with low support is penalized, while omitting a condition with high
support also incurs a penalty. For example, at $e=0.8$, mentioning
the condition scores $0$ and omitting it scores $-0.6$.
At $e=0.2$, the corresponding scores are $-0.6$ and $0.6$.
Thus supported assertions need no positive bonus to be favored:
correcting an omission already raises the reward.
The asymmetry makes suppressing a low-support assertion more valuable
than adding an equally strongly supported missing condition.
It encodes a particular error tradeoff, whose empirical effect is
evaluated against a symmetric reward. 
For a fixed study, $R_{\mathrm{asym}}$ assigns identical scores to reports with identical condition labels, irrespective of laterality, severity, location, or temporal comparisons.

\noindent\textbf{Turning report-level feedback into latent updates.}
\label{sec:latent_optimization}
At step $t$, we sample $K$ complete reports from
$\pi_{\theta,z_t}(\cdot\mid I)$ and score them with
$R_{\mathrm{adapt}}$.
The normalized advantage
$A_k=(R_{\mathrm{adapt}}(y_k,I)-\mu_R)/(\sigma_R+\epsilon)$
indicates whether report $y_k$ scores above or below its rollout group,
where $\mu_R$ and $\sigma_R$ are the group reward mean and standard
deviation. We then teacher-force each sampled report through the
generator and compute its mean token log-probability
$\bar\ell_z(y_k\mid I)=|y_k|^{-1}\log\pi_{\theta,z}(y_k\mid I)$.
The reward and labeler need not be differentiable: they provide fixed
scalar weights, while gradients flow through the report
log-probabilities to $z$.

We minimize the reward-weighted objective
\begin{equation}
\begin{split}
    \mathcal L(z)
    ={}&-\frac{1}{K}\sum_{k=1}^{K}A_k\bar\ell_z(y_k\mid I)\\
    &+\beta\,\widehat{\mathrm{KL}}_{\mathrm{k3}}
       \!\left(\pi_{\theta,z}\,\Vert\,\pi_{\theta,0}\right)
    +\lambda_\perp\mathcal L_\perp(z).
\end{split}
    \label{eq:objective}
\end{equation}
The first term encourages higher-reward reports and discourages
lower-reward ones, with length normalization controlling each report's
contribution. The KL term anchors the update to the matched zero-state
policy through the k3 estimate on the sampled tokens,
\begin{equation}
    \widehat{\mathrm{KL}}_{\mathrm{k3}}
    =\frac{1}{K}\sum_{k=1}^{K}\sum_{r=1}^{|y_k|}
    \left[e^{\delta_{k,r}}-\delta_{k,r}-1\right],
    \label{eq:kl_k3}
\end{equation}
where $\delta_{k,r}=\log\pi_{\theta,0}(y_{k,r}\mid I,y_{k,<r})
-\log\pi_{\theta,z}(y_{k,r}\mid I,y_{k,<r})$.
The final term penalizes latent alignment with a direction
estimated from rollout hidden states and selector scores.
With $h_k$ the mean-pooled hidden state of report $y_k$ at the
adapted layer and $s_k$ its selector score,
\begin{equation}
    \hat s_t=
    \frac{\sum_k(s_k-\bar s)(h_k-\bar h)}
    {\bigl\|\sum_k(s_k-\bar s)(h_k-\bar h)\bigr\|_2+\epsilon},
    \label{eq:selector_direction_main}
\end{equation}
\begin{equation}
    \mathcal L_\perp(z)=\sum_{j=1}^{m}
    \left(\frac{z_j^\top\hat s_t}{\|z_j\|_2+\epsilon}\right)^2,
    \label{eq:lperp_main}
\end{equation}
where $\bar s$ and $\bar h$ are rollout-group means and $z_j$ is the
$j$-th row of $z$ (Appendix~\ref{app:adaptation_details}).
Only $z$ is optimized, with advantages and the estimated direction
held fixed during each update. 

\noindent\textbf{Local analysis of latent adaptation.}
To isolate the reward-weighted term, consider a small gradient step
with the rollout group and advantages held fixed. Writing
$u_t(y)=\nabla_z\bar\ell_z(y\mid I)|_{z=z_t}$, this step is
$\Delta z=\eta K^{-1}\sum_{k=1}^{K}A_k u_t(y_k)$.
Under local smoothness, a first-order expansion for any fixed report
$y$ gives
\begin{equation}
\begin{split}
    &\bar\ell_{z_t+\Delta z}(y\mid I)-\bar\ell_{z_t}(y\mid I)\\
    &\quad=\frac{\eta}{K}\sum_{k=1}^{K}A_k\,
      u_t(y)^\top u_t(y_k)+O(\eta^2).
\end{split}
    \label{eq:local_latent_effect}
\end{equation}
For a report absent from the rollout group, the first-order change
is positive when its gradient aligns with the aggregate
advantage-weighted rollout gradient.
Appendix~\ref{app:adaptation_details} gives the derivation and
assumptions. Table~\ref{tab:component_analysis} evaluates the full
regularized update.

\subsection{Final Generation and Selection}
\label{sec:final_selection}

After adaptation, we retain a latent checkpoint $z_I^*$ using
$R_{\mathrm{adapt}}$, without consulting reference reports or
evaluation metrics. The retained state conditions the final pool
$\mathcal Y_{z_I^*}$: one report from the original images and seven
from augmented views in the main configuration.

The fixed selector combines condition-level support from BiomedCLIP
and CheXagent \citep{biomedclip2023,chexagent2024}.
BiomedCLIP scores fixed positive and negative prompts using a
two-way softmax over scaled image--text similarities; CheXagent
normalizes the next-token logits for Yes and No in condition-specific
visual queries. Writing their study-level support estimates as
$e_c^{\mathrm{BM}}(I)$ and $e_c^{\mathrm{CX}}(I)$, we score a report by
\begin{equation}
\begin{split}
    S_{\mathrm{select}}(y,I)
    =\sum_{c\in\mathcal C}g_c(y)
      \big[&(2e_c^{\mathrm{BM}}(I)-1)\\
      &+(2e_c^{\mathrm{CX}}(I)-1)\big].
\end{split}
    \label{eq:selector}
\end{equation}
The protocol aggregates each evidence model's support over the input
images by a condition-wise maximum and applies a degeneration penalty.
The selector proposes
$y_{\mathrm{sel}}=\arg\max_{y\in\mathcal Y_{z_I^*}}S_{\mathrm{select}}(y,I)$.
Reward-based return rules compare this candidate with the retained
greedy and initial Base reports (Appendix~\ref{app:report_return}).
The latent state is then discarded. Appendix~\ref{app:protocol}
details checkpoint retention, augmentation, and the inference budget.

The two scores have distinct roles. The adaptation reward evaluates
both asserted and omitted conditions to guide the latent update;
the selector aggregates support for conditions asserted in each
completed candidate. These proxy scores are never added together.
The selector remains fixed when comparing adapted and no-update
pools, so those comparisons isolate changes to candidate generation.

\begin{table*}[!t]
\caption{
\textbf{Main results.}
\methodname{} improves GREEN and RadFact-F1 over greedy decoding across all nine backbone--dataset pairs.
}
\label{tab:main_results}
\centering
\small
\setlength{\tabcolsep}{2pt}
{
\begin{tabular*}{\textwidth}{
@{\extracolsep{\fill}}l
ccccc
ccccc
ccccc
c@{}
}
\toprule
& \multicolumn{5}{c}{IU-XRAY ($n{=}296$)}
& \multicolumn{5}{c}{CheXpert Plus ($n{=}200$)}
& \multicolumn{5}{c}{MIMIC-CXR ($n{=}2{,}347$)}
& \multicolumn{1}{c}{Overall} \\
\cmidrule(lr){2-6}
\cmidrule(lr){7-11}
\cmidrule(lr){12-16}
\cmidrule(l){17-17}

Method
& \textbf{G} & \textbf{RF} & RaTE & R-L & CIDEr
& \textbf{G} & \textbf{RF} & RaTE & R-L & CIDEr
& \textbf{G} & \textbf{RF} & RaTE & R-L & CIDEr
& Avg. \\
\midrule

Qwen2.5-VL-3B
& 24.54 & 36.45 & 47.64 & 21.02 & 56.90
& 15.22 & 47.96 & 41.79 & 20.94 & 50.89
& 9.49  & 39.49 & 46.15 & 23.32 & 56.11
& 35.86 \\

\rowcolor{ELARow}
\quad $+$ \textbf{\textsc{\methodname}}
& \textbf{45.26} & \textbf{65.10}
& \textbf{49.45} & \textbf{23.62} & \textbf{69.66}
& \textbf{17.48} & \textbf{55.97}
& \textbf{41.93} & \textbf{21.08} & \textbf{53.73}
& \textbf{12.79} & \textbf{47.90}
& \textbf{47.71} & \textbf{23.37} & \textbf{58.56}
& \textbf{42.24} \\

\addlinespace[2pt]
\midrule
\addlinespace[2pt]

Qwen3-VL-4B
& 59.58 & 73.08 & 53.97 & 24.27 & 88.86
& 21.64 & 62.11 & \textbf{45.33} & 20.21 & 63.86
& 16.50 & 53.42 & 50.30 & 24.17 & 72.11
& 48.63 \\

\rowcolor{ELARow}
\quad $+$ \textbf{\textsc{\methodname}}
& \textbf{63.47} & \textbf{76.79}
& \textbf{54.83} & \textbf{24.88} & \textbf{91.99}
& \textbf{22.20} & \textbf{64.44}
& 45.11 & \textbf{20.52} & \textbf{67.78}
& \textbf{18.10} & \textbf{57.96}
& \textbf{51.16} & \textbf{24.28} & \textbf{74.70}
& \textbf{50.55} \\

\addlinespace[2pt]
\midrule
\addlinespace[2pt]

HuatuoGPT-7B
& 16.25 & 4.97 & 46.56 & 21.54 & 67.59
& 13.98 & 32.91 & 43.46 & \textbf{21.08} & 60.07
& 8.68  & 26.51 & 47.77 & 23.60 & 67.96
& 33.53 \\

\rowcolor{ELARow}
\quad $+$ \textbf{\textsc{\methodname}}
& \textbf{22.88} & \textbf{10.77}
& \textbf{47.51} & \textbf{22.65} & \textbf{71.70}
& \textbf{17.61} & \textbf{45.28}
& \textbf{45.10} & 21.03 & \textbf{63.72}
& \textbf{11.82} & \textbf{35.69}
& \textbf{48.91} & \textbf{24.11} & \textbf{70.91}
& \textbf{37.31} \\

\bottomrule
\end{tabular*}}

\end{table*}

\begin{table*}[!t]
\caption{
\textbf{Component analysis.}
Full \methodname{} achieves the highest GREEN and RadFact-F1 among the evaluated variants.
}
\label{tab:component_analysis}
\centering
\normalsize
\setlength{\tabcolsep}{6pt}
\renewcommand{\arraystretch}{1.10}

\begin{tabularx}{\linewidth}{>{\raggedright\arraybackslash}Xrrrrrr}
\toprule
Condition
& GREEN & RadFact-F1 & RaTE & ROUGE-L & CIDEr & Average \\
\midrule

Greedy decoding
& 24.54 & 36.45 & 47.64 & 21.02 & 56.90 & 37.31 \\

No update ($z{=}0$)
& 42.38 & 59.23 & 49.12
& \textbf{23.89} & \textbf{70.82} & 49.09 \\

Latent update only
& 40.61 & 57.05 & 48.88
& 22.75 & 64.91 & 46.84 \\

Shuffled evidence reward
& 42.81 & 62.07 & 49.23
& 23.76 & 68.59 & 49.29 \\

\midrule

\rowcolor{ELARow}
\textbf{\textsc{\methodname}}
& \textbf{45.26}
& \textbf{65.10}
& \textbf{49.45}
& 23.62
& 69.66
& \textbf{50.62} \\

\bottomrule
\end{tabularx}

\end{table*}

\section{Experiments}
\label{sec:experiments}

We first evaluate whether \methodname{} improves factuality across
frozen backbones and datasets, then separate the contributions of
evidence-based selection and latent adaptation. Additional comparisons
examine final-pool size, recovered findings, and the adaptation objective.

\subsection{Experimental Setup}
\label{sec:experimental_setup}

\noindent\textbf{Datasets and metrics.}
We evaluate on IU-XRAY~\citep{demner2016iucxr},
CheXpert Plus~\citep{chambon2024chexpertplus}, and
MIMIC-CXR~\citep{johnson2019mimic}, following the MedEvalKit
evaluation protocol~\citep{xu2025lingshu}.
Our primary factuality metrics are GREEN and RadFact-F1,
with GLM-4V-Flash used for RadFact-F1 evaluation
\citep{ostmeier2024green,bannur2024maira2,zhipu2024glm4vflash}.
We additionally report RaTE, ROUGE-L, and CIDEr to assess
clinical-entity consistency and reference-based report quality
\citep{zhao2024ratescore,lin2004rouge,vedantam2015cider}.
Table~\ref{tab:broader_metrics} adds further automatic metrics.
Table~\ref{tab:main_results} abbreviates GREEN, RadFact-F1, and ROUGE-L as G, RF, and R-L, respectively. In Table~\ref{tab:main_results}, Overall
averages the five metrics across all three datasets; bold marks
the better result within each Base--\methodname{} pair.

\noindent\textbf{Backbones and comparison protocols.}
We use three frozen VLMs: Qwen2.5-VL-3B~\citep{bai2025qwen25vl},
Qwen3-VL-4B~\citep{bai2025qwen3vl}, and the medical-specific
HuatuoGPT-7B~\citep{chen2024huatuogptvision}.
Each Base--\methodname{} pair uses the same backbone weights,
study IDs, and report prompt. Base denotes greedy decoding;
\methodname{} additionally performs latent adaptation and
candidate generation and selection. These comparisons evaluate
the complete inference procedures and are not compute-matched.
Unless otherwise stated, controlled analyses use Qwen2.5-VL-3B on
IU-XRAY; Appendix~\ref{app:nine_controls} repeats the selector and no-update controls in all nine settings.
Reference reports, test labels, and evaluation metrics are excluded from adaptation and selection.
Full decoding, optimization, and augmentation settings are provided
in Appendix~\ref{app:protocol}.

\subsection{Main Results}
\label{sec:main_results}

\noindent\textbf{Factuality improves across backbones and datasets.}
Table~\ref{tab:main_results} shows improvements in both primary
factuality metrics for all nine backbone--dataset combinations.
The largest gains occur for Qwen2.5-VL-3B on IU-XRAY, where
GREEN and RadFact-F1 increase by $20.72$ and $28.65$ points,
respectively. Gains also extend to the stronger Qwen3-VL-4B
baseline and the medical-specific HuatuoGPT-7B, although their
magnitude varies across models and datasets.
The broader report-quality metrics show a similar pattern:
\methodname{} improves $25$ of the $27$ RaTE, ROUGE-L, and
CIDEr scores. 
On IU-XRAY with Qwen2.5-VL-3B, the complete ELA procedure improves every reported metric over the base model, including RadGraph-F1 and inverse RadCliQ (Table~\ref{tab:broader_metrics}). 
These results establish the benefit of the complete
inference procedure; the following analyses identify which
components account for that benefit.

\begin{table*}[!t]
\caption{
\textbf{Selection and pool-size comparisons.}
Image-evidence selection outperforms consensus on shared candidates, while \methodname{} surpasses the larger fixed-policy pool on both factuality metrics.
}
\label{tab:pool_selector_comparison}
\label{tab:pool_comparison}
\label{tab:selector_comparison}
\centering
\normalsize
\setlength{\tabcolsep}{4.49150pt}
\renewcommand{\arraystretch}{1.06}
\begin{tabular}{lrrrrrr}
\toprule
Method & GREEN & RadFact-F1 & RaTE & ROUGE-L & CIDEr & Average \\
\midrule
Single sample & 30.42 & 38.15 & 47.32 & 21.85 & 57.95 & 39.14 \\
CCS consensus & 35.17 & 43.18 & 48.26 & 21.88 & 57.34 & 41.17 \\
Image-evidence selector (ours) & 44.84 & 57.92 & \textbf{50.06} & 23.66 & 68.56 & 49.01 \\
Fixed policy ($N{=}32$) & 43.62 & 63.80 & 49.11 & \textbf{23.72} & 67.76 & 49.60 \\
\rowcolor{ELARow}
\textbf{\textsc{\methodname}} ($N{=}8$) & \textbf{45.26} & \textbf{65.10} & 49.45 & 23.62 & \textbf{69.66} & \textbf{50.62} \\
\bottomrule
\end{tabular}
\end{table*}

\subsection{Source of Improvements}
\label{sec:source_of_improvements}

\noindent\textbf{Evidence-based selection on a shared candidate pool.}
We first hold candidate generation fixed and vary only the selector.
The official CCS \texttt{qwen\_vl\_emb} consensus selector
\citep{ccs2026} improves over a single sampled report.
Applying our frozen image-evidence selector to these same
candidates yields a further $9.67$-point improvement in GREEN
and $14.74$ points in RadFact-F1 (Table~\ref{tab:pool_selector_comparison}).
Because the candidate pool is shared, this comparison attributes
the gain to the selection rule rather than to different generated
reports. 
This advantage extends across all nine backbone--dataset settings: on shared candidate pools, our selector outperforms CCS on both metrics (Table~\ref{tab:shared_nine}).

\begin{table}[t]
\caption{\textbf{Shared-pool selection across nine settings.} CCS versus our selector on the same candidates (GREEN / RadFact-F1).}
\label{tab:shared_nine}
\centering\small
\setlength{\tabcolsep}{3pt}
\begin{tabular*}{\linewidth}{@{\extracolsep{\fill}}llcc}
\toprule
Dataset & Backbone & CCS & Our selector \\
\midrule
IU-XRAY & Qwen2.5-VL-3B & 35.17 / 43.18 & 44.84 / 57.92 \\
 & Qwen3-VL-4B & 59.06 / 74.31 & 60.87 / 75.46 \\
 & HuatuoGPT-7B & 14.40 / 4.02 & 18.33 / 6.86 \\
\midrule
CheXpert Plus & Qwen2.5-VL-3B & 16.31 / 48.09 & 17.25 / 54.86 \\
 & Qwen3-VL-4B & 15.54 / 57.44 & 16.43 / 61.78 \\
 & HuatuoGPT-7B & 10.68 / 29.01 & 11.26 / 34.45 \\
\midrule
MIMIC-CXR & Qwen2.5-VL-3B & 9.32 / 38.31 & 12.48 / 46.66 \\
 & Qwen3-VL-4B & 14.07 / 51.83 & 15.23 / 54.83 \\
 & HuatuoGPT-7B & 8.90 / 27.19 & 10.01 / 29.61 \\
\bottomrule
\end{tabular*}
\end{table}

\noindent\textbf{Latent adaptation adds to selection.}
We next isolate the latent update using the component-study protocol
in Table~\ref{tab:component_analysis}.
All non-greedy variants use a final pool of $N=8$.
The no-update control retains the adaptation rollout schedule
while fixing $z=0$, as specified in Appendix~\ref{app:protocol}.
With the selector held fixed, \methodname{} improves GREEN
by $2.88$ points and RadFact-F1 by $5.87$ over this control.
Latent adaptation without the final selector also performs below
the complete method on both factuality metrics, supporting
the use of adaptation and selection together.
To examine the role of report-specific feedback, we shuffle
the report--reward pairing while retaining both components. Across the nine settings, RadFact-F1 improves in eight and
GREEN in five, with mean gains of $1.78$ and $0.27$ points,
respectively (Table~\ref{tab:updates_nine}); Table~\ref{tab:condition_nine} breaks these changes down into extra and missed findings.
This lowers GREEN by $2.45$ points and RadFact-F1 by $3.03$,
indicating that correctly associating feedback with the sampled
reports contributes to the adaptation gain.

\noindent\textbf{Adaptation versus a larger final candidate pool.}
Having isolated the update, we compare it with increasing the
number of fixed-policy candidates.
Table~\ref{tab:pool_selector_comparison} shows that \methodname{}
with $N=8$ final candidates exceeds the fixed-policy $N=32$
configuration on both GREEN and RadFact-F1.
This suggests that adapting the generator can improve the quality
available to a small final pool. The comparison concerns final-pool size, not total inference cost: \methodname{} also generates reports during latent optimization. 
ELA takes $3.17\times$ as long as eight-candidate selection and
$15.3\%$ longer than the no-update pipeline (Table~\ref{tab:inference_cost}). Four scheduled
iterations with four rollout reports each yield $45.12$ GREEN
and $62.17$ RadFact-F1 with 16 adaptation
rollouts, versus 48 by default (Table~\ref{tab:budget_sweep}). Full pool-size and budget comparisons
appear in Appendix~\ref{app:budget_evidence}.

\begin{table}[t]
\caption{\textbf{Rollout budget.} $T$ steps $\times$ $K$ rollouts per step; the default is $6\times8$.}
\label{tab:budget_sweep}
\centering\small
\setlength{\tabcolsep}{2pt}
\begin{tabular}{lcccccc>{\columncolor{ELARow}}c}
\toprule
$T\times K$ & 1$\times$4 & 1$\times$8 & 2$\times$4 & 2$\times$8 & 4$\times$4 & 4$\times$8 & \multicolumn{1}{c}{6$\times$8} \\
\midrule
GREEN & 43.74 & 41.45 & 43.66 & 43.54 & 45.12 & 44.71 & \textbf{45.26} \\
RadFact-F1 & 61.40 & 56.69 & 61.72 & 62.30 & 62.17 & 62.75 & \textbf{65.10} \\
\bottomrule
\end{tabular}
\end{table}

\begin{figure}[t]
    \centering
    \includegraphics[width=\linewidth]{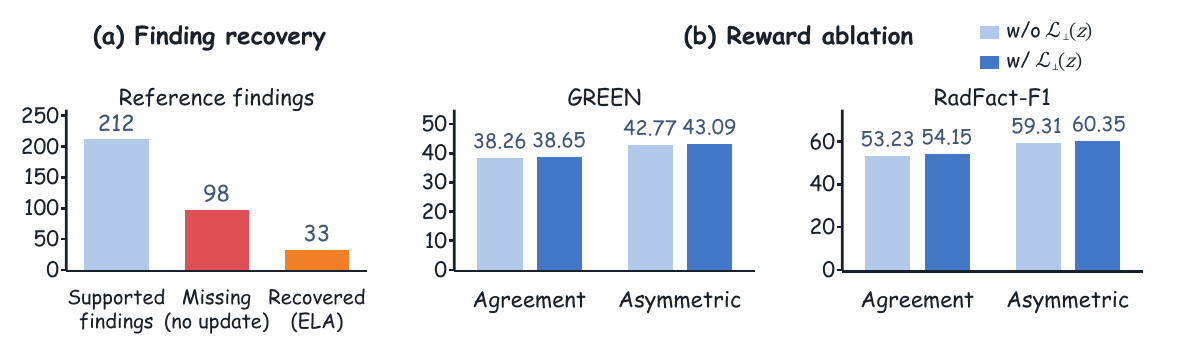}
    \caption{
    \textbf{Candidate-content and adaptation-objective diagnostics.}
    IU-XRAY with frozen Qwen2.5-VL-3B.
    (a) Findings present in the adapted pool that were absent from
    the matched no-update pool, using $N=8$ final candidates.
    (b) Holding CheXagent-only evidence fixed: symmetric and asymmetric rewards, with and without $\mathcal L_\perp$.
    Reference findings are used only for the retrospective audit.
    }
    \label{fig:adaptation_diagnostics}
    \label{fig:pool_reachability}
    \label{fig:reward_design}
\end{figure}

\noindent\textbf{Changes in candidate content.}
The adapted $N=8$ pool contains $33$ of the $98$ reference findings
absent from the designated no-update pool
(Fig.~\ref{fig:adaptation_diagnostics}a).
Mean candidate GREEN also rises from $22.46$ to $27.57$.
The retrospective study-level audit finds larger adaptation gains
when the initial report contains multiple reference-discordant
assertions; reports without such assertions can regress
(Table~\ref{tab:initial_mismatch}; Appendix~\ref{app:study_reward}). 
Together with the no-update and shuffled-reward controls,
the result supports the role of evidence-guided updates in
changing the candidates available for selection.

\begin{table}[t]
\caption{\textbf{Study-level analysis.} Extra: assertions in the initial greedy report absent from the reference. Scores are G / RF; $\Delta$ is ELA minus Select.}
\label{tab:initial_mismatch}
\centering\small
\setlength{\tabcolsep}{3.5pt}
\renewcommand{\arraystretch}{1.08}
\begin{tabular}{ccc>{\columncolor{ELARow}}cc}
\toprule
Extra & n & Select & \multicolumn{1}{c}{ELA} & $\Delta$G / $\Delta$RF \\
\midrule
0 & 82 & 56.68 / 78.01 & 52.12 / 74.74 & $-$4.56 / $-$3.27 \\
1 & 40 & 39.59 / 51.37 & 38.15 / 59.87 & $-$1.44 / +8.50 \\
$\geq$2 & 174 & 36.29 / 52.19 & 43.65 / 61.76 & +7.37 / +9.57 \\
\bottomrule
\end{tabular}
\end{table}

\noindent\textbf{Reward design and regularization.}
Finally, we examine the choices within latent adaptation
(Fig.~\ref{fig:adaptation_diagnostics}b).
With CheXagent-only evidence held fixed, the asymmetric reward
outperforms symmetric agreement both with and without
$\mathcal L_\perp$, while the regularizer provides smaller additional
gains (Fig.~\ref{fig:adaptation_diagnostics}b).
The benefit of the regularizer therefore depends on the reward
formulation; the ablation supports its empirical use without
establishing independence between adaptation and selection.
Additional placement studies in Appendix~\ref{app:latent_diagnostics}
show that the tested early-layer configurations outperform
the no-update control, whereas the tested late-layer
configurations do not.

\noindent\textbf{Evidence-model dependence.}
Removing CheXagent from either adaptation or selection lowers both
factuality metrics. Adaptation also improves over selection with
TorchXRayVision-only feedback and a BiomedCLIP-only selector, reaching
$37.36$ GREEN and $54.46$ RadFact-F1 compared with $32.00$ / $45.75$
for selection alone. CheXagent nevertheless contributes substantially:
on the same rerun pool, removing it from selection lowers the scores
from $43.40$ / $60.58$ to $38.16$ / $54.33$.
Appendix~\ref{app:budget_evidence} reports the source ablations,
evidence-model measurements, and calibration scope.

\noindent\textbf{Prompt and optimizer comparisons.}
Single-report LTPO with image evidence reaches $46.02$ GREEN and
$60.77$ RadFact-F1, compared with $38.28$ / $49.60$ with its original
confidence feedback (Table~\ref{tab:feedback_transfer}). ELA updates improve both metrics with the default
prompt but lower both with the stronger LTPO prompt.
Writing the evidence directly into the prompt does not help: listing
all 13 condition probabilities gives $3.28$ / $11.65$, and listing the
supported findings gives $14.45$ / $28.82$, versus $24.54$ / $36.45$
for the original greedy prompt.
Appendix~\ref{app:ltpo_comparisons} gives the full prompt, latent-state,
and direct-conditioning comparisons.

\begin{table}[t]
\caption{\textbf{Feedback transfer to LTPO.} Settings of the evidence-guided variant are in Appendix~\ref{app:ltpo_comparisons}.}
\label{tab:feedback_transfer}
\centering\small
\setlength{\tabcolsep}{4pt}
\begin{tabular}{llcc}
\toprule
Method & Feedback & GREEN & RadFact-F1 \\
\midrule
LTPO & Model confidence & 38.28 & 49.60 \\
LTPO + evidence & Image evidence & 46.02 & 60.77 \\
\bottomrule
\end{tabular}
\end{table}

\begin{figure}[t]
    \centering
    \includegraphics[width=\linewidth]{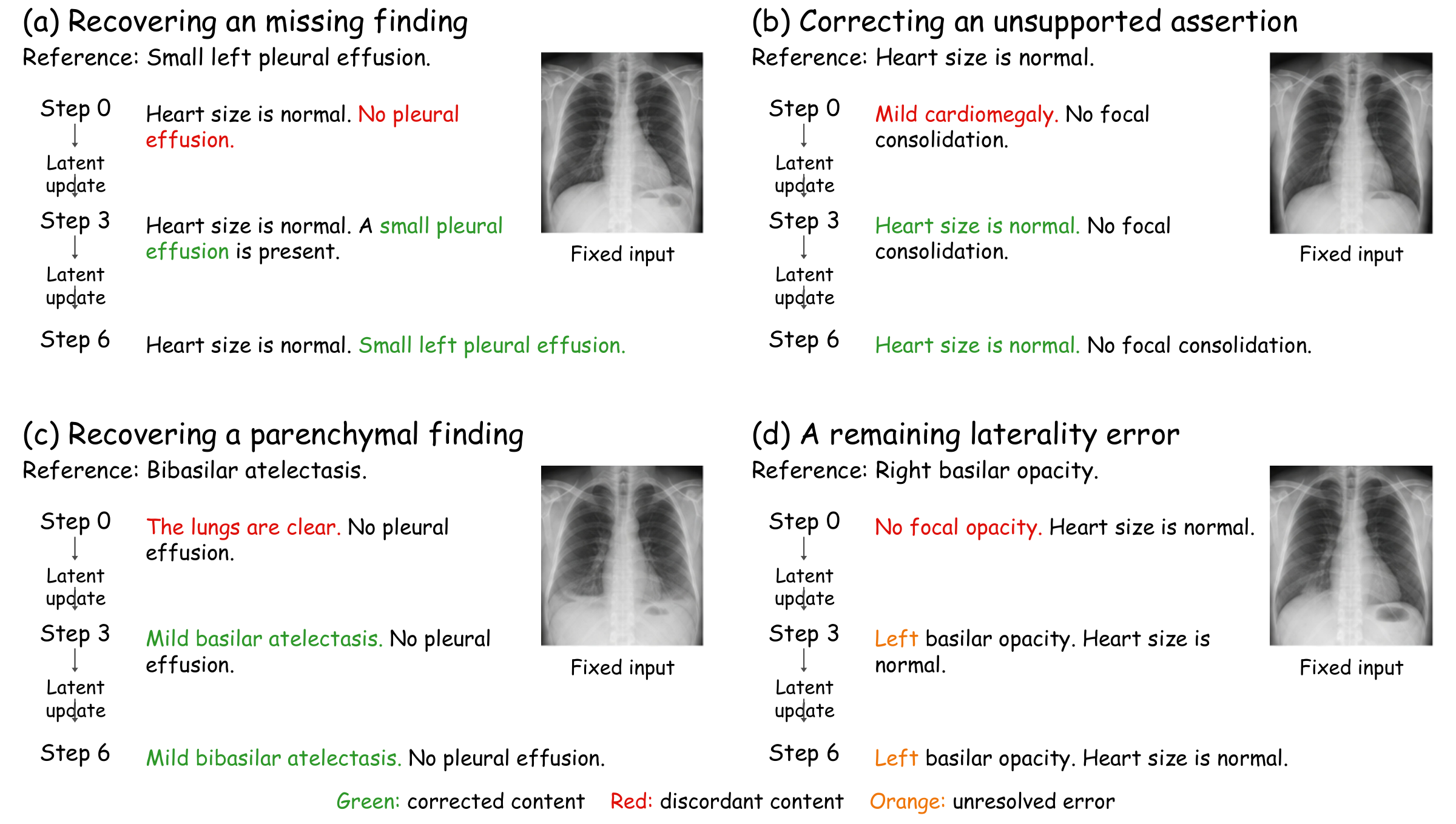}
\caption{
\textbf{Schematic examples of report changes under latent adaptation.}
Each panel holds the image input fixed, with the reference line
specifying an intended finding. The examples contrast corrections
in finding presence with residual errors in clinical attributes.
}
\label{fig:qualitative_illustration}
\end{figure}

\noindent\textbf{Scope of condition-level feedback.}
Figure~\ref{fig:qualitative_illustration} illustrates the distinction
between recovering a finding and specifying its clinical attributes. Relative to selection alone, GREEN's error audit shows fewer
false findings and location errors, but more missed findings and
comparison errors (Table~\ref{tab:clinical_errors}).
For a fixed study, the adaptation reward assigns identical scores
to reports with the same condition labels, even when their laterality,
anatomical extent, or severity differs. Such attributes can change
during generation, but their correctness is not explicitly supervised
by the current feedback.

\begin{table}[t]
\caption{\textbf{GREEN error counts} over the 296 IU-XRAY studies. Base: greedy decoding; Select: selection alone.}
\label{tab:clinical_errors}
\centering\small
\setlength{\tabcolsep}{4pt}
\renewcommand{\arraystretch}{1.08}
\begin{tabular}{lcc>{\columncolor{ELARow}}c}
\toprule
Error & Base & Select & \multicolumn{1}{c}{ELA} \\
\midrule
(a) False finding & 448 & 300 & 237 \\
(b) Missing finding & 516 & 519 & 524 \\
(c) Location / position & 38 & 33 & 22 \\
(d) Severity & 8 & 10 & 5 \\
(e) Extra comparison & 46 & 21 & 30 \\
(f) Missing comparison & 9 & 12 & 13 \\
\bottomrule
\end{tabular}
\end{table}

\section{Conclusion}
\label{sec:conclusion}

We identify a \emph{coverage--quality gap} in test-time radiology report generation: larger candidate pools increase finding coverage without reliably improving the selected report. \textsc{\methodname} introduces temporary latent tokens for each sample and optimizes them using condition-level visual evidence while keeping the VLM frozen. The optimized state guides final candidate generation, followed by evidence-based report selection. Across three frozen backbones and three chest X-ray datasets, \textsc{\methodname} consistently improves factuality over greedy decoding. On IU-XRAY, image-evidence selection outperforms CCS on the same candidate pool, while \textsc{\methodname} with $N{=}8$ final candidates outperforms a fixed-policy pool with $N{=}32$. These results show that evidence-grounded latent reasoning improves report generation by reshaping the candidate-generating distribution before final report selection.

\label{audit:main_end}
\section*{AI Use Statement}
We used AI tools to polish the writing of this manuscript, including grammar, clarity, and concision. The use of pretrained models for report generation, image-evidence assessment, and automated evaluation is part of our research methodology and is documented in the paper. The authors are responsible for the research design, implementation, experimental analysis, and conclusions. We reviewed all AI-assisted text before incorporating it and remain responsible for the final manuscript.

\section*{Impact Statement}
This work aims to improve the factual grounding of automatically generated radiology reports. \textsc{\methodname} studies radiology report generation using the existing IU-XRAY, CheXpert Plus, and MIMIC-CXR benchmarks. Pretrained generators, evidence models, and automated evaluators may inherit biases from their training data and can produce incorrect or incomplete assessments. Condition-level visual support does not verify every clinical statement in a generated report. Improvements in automatic factuality metrics do not establish clinical safety, demographic fairness, or uniform benefits across clinical conditions; our analysis also identifies condition-specific performance degradations. The method is intended for research, and any clinical use would require prospective validation and review by qualified clinicians. Access to and use of the underlying images and reports remain subject to the original datasets' access requirements and data-use terms.

\bibliography{ref}
\bibliographystyle{icml2027}
\newpage
\appendix
\onecolumn
\renewcommand{\thetable}{A\arabic{table}}
\renewcommand{\thefigure}{A\arabic{figure}}
\renewcommand{\theequation}{A\arabic{equation}}
\renewcommand{\theHtable}{A\arabic{table}}
\renewcommand{\theHfigure}{A\arabic{figure}}
\renewcommand{\theHequation}{A\arabic{equation}}
\renewcommand{\theHequation}{A\arabic{equation}}
\setcounter{table}{0}
\setcounter{figure}{0}
\setcounter{equation}{0}
\section*{Appendix}
\subsection*{Reproducibility}
Section~\ref{sec:method} specifies the latent-state parameterization, evidence-grounded reward, optimization objective, and final report-selection procedure. Section~\ref{sec:experiments} describes the datasets, frozen backbones, evaluation metrics, and comparison protocols. Appendix~\ref{app:protocol} provides the optimization schedule, evidence-model configuration, augmentation settings, candidate budgets, and evaluation conventions. Appendix~\ref{app:latent_diagnostics} reports latent-token placement studies and condition-level error analyses. Reference reports, test labels, and downstream evaluation metrics are excluded from latent-state optimization and final report selection.

\section{Experimental Protocol}
\label{app:protocol}

\noindent\textbf{Evaluation setup.}
We evaluate Qwen2.5-VL-3B, Qwen3-VL-4B, and HuatuoGPT-7B on
the IU-XRAY, CheXpert Plus, and MIMIC-CXR splits used by MedEvalKit.
Each Base--\methodname{} pair uses the same study IDs, frozen
backbone weights, and report prompt. Base uses greedy decoding,
whereas \methodname{} includes latent adaptation, candidate
generation, and final selection. These comparisons evaluate the
complete inference procedures and are not compute-matched.
Unless otherwise stated, component and placement studies use
Qwen2.5-VL-3B on IU-XRAY.

Following the MedEvalKit protocol, the reference supplied to the
evaluation suite concatenates the findings and impression fields as
``Findings: \{findings\} Impression: \{impression\}.''
GREEN and RadFact-F1 are the primary metrics, with GLM-4V-Flash used
for RadFact-F1 evaluation; RaTE, ROUGE-L, and CIDEr are secondary
metrics. All metric values are reported on a $100\times$ scale.
Evaluation runs separately from generation and latent optimization.
Reference reports, test labels, and downstream evaluation scores
are not available to adaptation, checkpoint retention, or final
selection. No hyperparameter is selected using the evaluated test
references.

\noindent\textbf{Latent state and optimization.}
The main configuration uses two zero-initialized latent vectors at
reserved positions preceding the image tokens, with injection before
the first language-decoder block. Only these vectors are optimized;
the backbone, visual evidence models, and report labeler remain frozen.
The state is initialized independently for every study and discarded
after final selection. No pretrained prompt is loaded.

We schedule $T=6$ iterations with $K=8$ rollout reports per iteration.
The implementation uses AdamW8bit with learning rate $10^{-2}$,
$(\beta_1,\beta_2)=(0.9,0.999)$, optimizer epsilon $10^{-8}$, and
zero weight decay. We clip the latent-gradient norm at $1.0$ before
each optimizer step. The KL coefficient is $\beta=0.1$, and the
selector-direction penalty uses $\lambda_\perp=1.0$.
The advantage denominator uses epsilon $10^{-6}$; direction and
latent-vector normalization use epsilon $10^{-8}$.
These constants serve different numerical roles.

\noindent\textbf{Decoding and stopping.}
Adaptation rollouts use the original study images, sampling temperature
$1.0$, top-$p=0.95$, and a maximum of $200$ new tokens.
Checkpoint evaluation and final candidate generation use greedy
decoding with a maximum of $512$ new tokens.
The repetition penalty is $1.0$ in all three stages.
Sampling inherits top-$k$ from the loaded backbone's generation
configuration; the inference wrapper does not override it.
Generation stops at a model-defined end-of-sequence token or the
stage-specific length limit. Padding is removed before report scoring.

\noindent\textbf{Degenerate reports and group advantages.}
A report is degenerate if it is empty, contains the placeholder
\texttt{\{\}}, or has fewer than four alphanumeric tokens after
removing the findings and impression headings.
Reports with at least $20$ tokens are also rejected when their ratio
of unique tokens to total tokens is below $0.25$.
The reward service assigns these reports $-9.0$.
For optimization, rewards at or below $-4.5$ identify degenerate
rollouts; they are excluded from the group mean and sample standard
deviation. With at least two valid rewards and standard deviation
above $10^{-6}$, valid advantages follow Equation~\ref{eq:advantage}
and degenerate rollouts receive advantage $-1.5$.
If valid and degenerate rollouts coexist but the valid rewards have
insufficient variation, their advantages are $+1.5$ and $-1.5$,
respectively. Otherwise, an all-degenerate or constant-reward group
skips the update. Thus $T$ counts scheduled iterations rather than
guaranteed optimizer steps.

\noindent\textbf{KL estimation and selector-direction regularization.}
The reference forward pass disables latent injection while retaining
the same input and reserved token positions.
For sampled token $y_{k,r}$, let
$\delta_{k,r}=\log\pi_{\theta,0}(y_{k,r}\mid I,y_{k,<r})
-\log\pi_{\theta,z}(y_{k,r}\mid I,y_{k,<r})$.
The implemented k3 estimate is
\[
\widehat{\mathrm{KL}}_{\mathrm{k3}}
=\frac{1}{K}\sum_{k=1}^{K}\sum_{r=1}^{L_k}
\left[\exp(\delta_{k,r})-\delta_{k,r}-1\right].
\]
The policy-gradient term averages each report's token log-probabilities,
whereas the KL term sums over tokens before averaging over reports.
The selector direction uses the frozen selection scores and
mean-pooled generated-token hidden states at the deepest adapted layer.
The penalty sums over all latent vectors at all adapted layers.
Both advantages and the estimated direction are detached during
optimization; Appendix~\ref{app:adaptation_details} gives the equations.

\noindent\textbf{Visual evidence for adaptation and selection.}
The asymmetric reward uses CheXagent and TorchXRayVision (XRV)
condition scores, with equal-weight fusion after aggregating each
model's evidence across the original study images
\citep{chexagent2024,cohen2022torchxrayvision}:
$e_c^{\mathrm{adapt}}(I)=
[e_c^{\mathrm{CX}}(I)+e_c^{\mathrm{XRV}}(I)]/2$.
The evidence cache stores a condition-wise maximum across images
for each model. CheXagent-2-3b support is the two-way softmax of
Yes and No logits at the first answer-token position.
The reward service uses the stored support scores directly, without
fitting an additional calibration model or subtracting per-condition
medians in this asymmetric-reward branch.
Evidence comes from the original images and stays fixed across
latent updates and augmented-view generation.
The IU-XRAY caches contain matching entries for all $296$ studies.

Final report selection uses the BiomedCLIP--CheXagent positive-claim
score in Equation~\ref{eq:selector}, with a separate maximum over
images for each model. BiomedCLIP uses a two-way softmax over scaled
similarities to fixed positive and negative condition prompts.
The selector excludes \emph{No Finding} and assigns degenerate
reports a score of $-9.0$. Adaptation reward and selection score
are evaluated separately and are never added together.

\noindent\textbf{Report labels and condition weights.}
Reports are labeled by \texttt{f1chexbert} in \texttt{rrg} mode,
using the CheXbert checkpoint supplied through
\texttt{StanfordAIMI/RRG\_scorers} \citep{smit2020combining}.
Positive and uncertain labels map to $g_c(y)=1$; negative and blank
labels map to zero. Empty reports receive an all-zero label vector
and are handled by the degeneration rule above.
We exclude \emph{No Finding} from reward and selection scoring.

The inverse-prior weights use $\gamma=0.5$ and
$\epsilon_q=10^{-3}$. The implementation fixes the following $q_c$
values, using them as condition-prior constants rather than estimating
them from the evaluated test references:
\begin{center}
\begin{tabular*}{\linewidth}{@{\extracolsep{\fill}}lr@{}}
\toprule
Condition & $q_c$ \\
\midrule
Enlarged Cardiomediastinum & 0.10 \\
Cardiomegaly & 0.12 \\
Lung Opacity & 0.24 \\
Lung Lesion & 0.04 \\
Edema & 0.13 \\
Consolidation & 0.07 \\
Pneumonia & 0.05 \\
Atelectasis & 0.16 \\
Pneumothorax & 0.04 \\
Pleural Effusion & 0.26 \\
Pleural Other & 0.02 \\
Fracture & 0.04 \\
Support Devices & 0.30 \\
\bottomrule
\end{tabular*}
\end{center}

\noindent\textbf{Checkpoint retention.}
For the full method, we evaluate one greedy report after each
scheduled iteration and retain the checkpoint with the highest
adaptation reward.

\noindent\textbf{Final candidates and image augmentation.}
The retained state conditions $N=8$ final reports: seven from
augmented versions of the complete image set and one from the original images, all decoded greedily. Each image in each augmented version independently receives a random ordering of the three transforms below.
Their application probabilities are $0.7$, $0.6$, and $0.4$ for
crop, brightness/contrast, and window-level adjustment, respectively.

For cropping, a scale $s\sim\mathcal U(0.82,0.97)$ multiplies both
image height and width, rounded to the nearest integer.
The crop location is sampled uniformly among valid positions.
Thus the interval specifies retained side lengths; the corresponding
area fraction is approximately $s^2$.
Brightness/contrast uses Albumentations
\texttt{RandomBrightnessContrast} with brightness limit $0.08$
and contrast limit $0.10$.
The contrast multiplier lies in $[0.90,1.10]$, and the brightness
offset lies in $[-0.08,0.08]$ times the maximum image intensity.

For window-level adjustment, let $l$ and $h$ be the image's second
and $98$th intensity percentiles, and set $r=\max(h-l,1)$.
The center is $(l+h)/2+u r$, where $u\sim\mathcal U(-0.15,0.15)$,
and the width is $v r$, where $v\sim\mathcal U(0.6,1.4)$.
Intensities are remapped linearly within that window, clipped to
$[0,255]$, and converted to 8-bit values. The width divisor is
bounded below by $1$.
This preset does not use flips, rotations, geometric distortions,
blur, or hue/saturation perturbations.

\noindent\textbf{Final report return.}
\phantomsection\label{app:report_return}
The retained greedy report is returned when all selection scores
tie or the selected candidate fails to improve its adaptation reward.
For the full method, the initial Base report remains eligible and
is returned if the output does not improve its reward.
These decisions use image-derived feedback without reference reports
or evaluation metrics.

\noindent\textbf{Component controls (Table~\ref{tab:component_analysis}).}
\phantomsection\label{app:component_protocol}
The matched no-update control retains the reserved latent positions,
injection configuration, $T=6$, $K=8$ rollout schedule, checkpoint
evaluation, decoding settings, evidence interface, and selector,
while fixing $z=0$. It performs no backward pass or optimizer step.
This matches rollout and evaluation opportunities rather than FLOPs
or wall-clock time. Unlike this control, greedy Base performs no
adaptation rollouts or final-pool selection.

The \emph{Latent update only} control retains the optimization and
checkpoint-evaluation procedure but omits final-pool selection.
It returns the retained checkpoint's greedy report.
For \emph{Shuffled evidence reward}, each iteration independently
permutes the $K$ rewards within its rollout group before computing
advantages. This branch retains the final scheduled checkpoint
so reward-based checkpoint selection cannot restore the disrupted
pairing. It then generates and selects from a final pool of $N=8$.
The retained-report comparison still applies, but the additional
Base-report check is disabled for this control.

\noindent\textbf{Final-pool comparison (Table~\ref{tab:pool_selector_comparison}).}
\phantomsection\label{app:pool_protocol}
The fixed-policy $N=32$ row follows the matched no-update protocol
above, with $31$ augmented greedy reports and one original-image
greedy report. The adapted $N=8$ row uses the retained latent state
to generate seven augmented reports and one original-image report,
also greedily. Both use the same BM+CX selector and return rules.
The comparison varies final-pool size and latent adaptation.

\noindent\textbf{Reward and regularization ablation
(Fig.~\ref{fig:adaptation_diagnostics}(b)).}
\phantomsection\label{app:reward_protocol}
The symmetric alternative to the asymmetric adaptation reward is
$R_{\mathrm{agree}}(y,I)=13^{-1}\sum_{c\in\mathcal C}
(2g_c(y)-1)(2e_c^{\mathrm{CX}}(I)-1)$. 
Both reward formulations use CheXagent-only evidence for this controlled comparison. The default method uses the CX/XRV mean described above.
For each reward formulation, we compare latent
optimization with and without $\mathcal L_\perp(z)$. Final BM+CX selection stays fixed.

\noindent\textbf{Inference budget.}
Adaptation schedules $T K=48$ rollout reports, in addition to
checkpoint-evaluation decodes and, when selection is enabled, the
final candidate pool. Consequently, $N$ describes final candidates
rather than the total generation or computation budget.

\noindent\textbf{Reference-finding recovery audit.}
\phantomsection\label{app:recovery_protocol}
For Figures~\ref{fig:fixed_policy_diagnostics}(b) and
\ref{fig:adaptation_diagnostics}(a), we label reference reports and
candidates using CheXbert in \texttt{rrg} mode.
We retain the $13$ conditions excluding \emph{No Finding}, 
mapping positive and uncertain labels to one, and negative and blank labels to zero, as specified above. The audit uses reference-label support, without an additional
image-evidence filtering step. A finding is counted as a
study--condition pair, and is present in a candidate pool if any
report asserts it. Across $296$ studies, a designated matched
no-update pool with $N=8$ misses $98$ of the $212$ reference findings.
These $98$ pairs form the fixed denominator for the recovery analysis. For Figure~\ref{fig:adaptation_diagnostics}(a), both pools contain $N=8$ reports for the same $296$ studies.
The adapted pool contains $33$ of the $98$ previously missing pairs, leaving $65$ unrecovered. 

The newly generated $N=8$ pool provides a comparison at the same
candidate budget, allowing recovery from regenerating candidates
to be compared with recovery at a larger pool size. Reusing the
pool that defines the missing findings would give zero recovery
by construction.

We separately generate comparison pools with $N\in\{4,8,16,32\}$
for the same studies, keeping $z=0$ and using one original-image
report and $N-1$ augmented-view reports, each decoded greedily.
These audit runs skip latent-optimization iterations and use the
\texttt{clinical} augmentation preset. The pools are not nested
subsets of a common larger pool. They recover $16$, $24$, $38$, and
$64$ of the fixed $98$ missing pairs, respectively. Recovery is
micro-averaged: we sum recovered pairs over all studies and divide
by $98$, giving $16.33\%$, $24.49\%$, $38.78\%$, and $65.31\%$.
The quality curve in panel (a) comes from separate no-update runs. Reference labels are used only for this
retrospective audit and are unavailable during inference.

\noindent\textbf{Adapted-pool selection audit.}
Figure~\ref{fig:fixed_policy_diagnostics}(c) uses a separate archived
candidate audit on the same $296$ studies, $m=2$, $T=6$, $K=8$, and a final
pool of $N=8$. This audit differs from the fixed-policy diagnostics
in panels (a,b). The three bars report RadFact-F1 for the candidate
selected before fallback, the candidate with the highest adaptation
reward, and the candidate with the highest RadFact-F1, respectively.
The last choice uses reference-based evaluation unavailable during
inference.

\section{Latent-State Diagnostics}
\label{app:latent_diagnostics}

\subsection{Decoder-Depth Placement}
\label{app:depth_placement}

Table~\ref{tab:placement_depth_full} compares latent injection at
early and late decoder layers while keeping the backbone frozen.
Both early placements improve GREEN and RadFact-F1 over the matched
no-update control, whereas both late placements score below it on
these two metrics. Extending early injection from one layer to nine
leaves lowers GREEN and RadFact-F1. Under this diagnostic
protocol, modifying the latent context earlier is therefore more
effective than increasing the number of injection layers. The results
support the choice of a single early injection site among the tested configurations.

\begin{table}[htbp]
\caption{
\textbf{Latent injection depth.}
Early-layer injection achieves higher GREEN and RadFact-F1 than late-layer injection in this diagnostic.
}
\label{tab:placement_depth_full}
\centering
\normalsize
\setlength{\tabcolsep}{3pt}
\begin{tabular*}{\textwidth}{@{\extracolsep{\fill}}lrrrrr@{}}
\toprule
Placement & GREEN & RF & RaTE & R-L & CIDEr \\
\midrule
Matched no-update ($z{=}0$)
& 42.38 & 59.23 & 49.12 & 23.89 & 70.82 \\
\midrule
Early, 1 block (pre-1) & 45.26 & 65.10 & 49.45 & 23.62 & 69.66 \\
Early, 9 blocks (1--9) & 45.00 & 61.74 & 50.37 & 24.09 & 70.11 \\
Late, 1 block (pre-36) & 40.28 & 58.28 & 49.17 & 23.96 & 69.37 \\
Late, 9 blocks (28--36) & 38.01 & 56.69 & 48.50 & 23.72 & 67.11 \\
\bottomrule
\end{tabular*}
\end{table}

\subsection{Latent-Token Insertion Position}
\label{app:insertion_position}

Table~\ref{tab:placement_position_full} compares two latent-token
insertion positions against a selection-only baseline in a separate
nine-layer diagnostic. The baseline keeps $z=0$ and performs no
adaptation rollouts. It selects among $N=8$ greedy reports:
one from the original images and seven from augmented views.
The $\Delta$ column reports the GREEN-point gain over this baseline. Placing the latent tokens before the image tokens yields a small numerical advantage over placing them between the image and text tokens.

\begin{table}[htbp]
\caption{
\textbf{Latent-token insertion position.}
Both insertion positions improve GREEN over selection only.
}
\label{tab:placement_position_full}
\centering
\normalsize
\setlength{\tabcolsep}{3.5pt}
\begin{tabular*}{\textwidth}{@{\extracolsep{\fill}}lcc@{}}
\toprule
Configuration & GREEN & $\Delta$ \\
\midrule
Selection only ($z{=}0$) & 39.89 & 0.00 \\
Before image tokens & 44.37 & +4.48 \\
Between image and text tokens & 43.99 & +4.10 \\
\bottomrule
\end{tabular*}
\end{table}

\subsection{Condition-Level Error Analysis}
\label{app:condition_analysis}

\begin{figure}[!ht]
\centering
\includegraphics[width=0.98\textwidth]{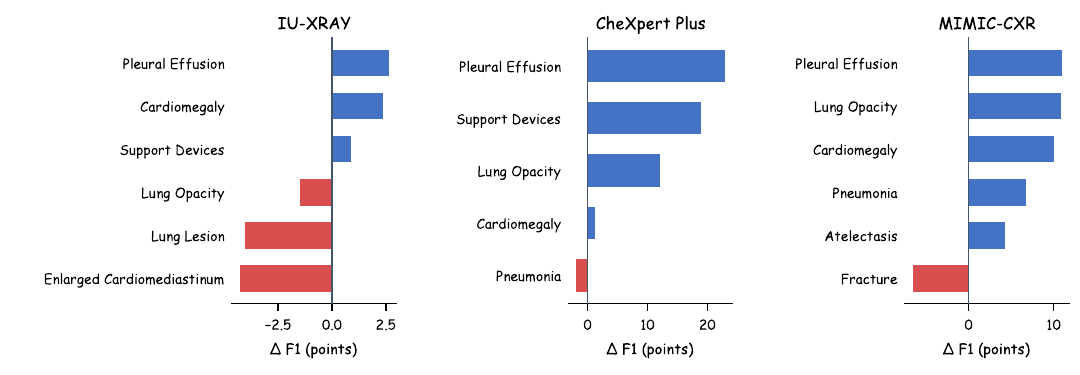}
\caption{Reported changes in condition-level CheXbert-F1 under
\methodname{} on three chest X-ray datasets. Each panel displays a
subset of conditions. Blue and red bars indicate positive and negative
F1-point changes, respectively; horizontal-axis scales differ across
panels.}
\label{fig:error_breakdown}
\end{figure}

The condition-level analysis in Figure~\ref{fig:error_breakdown}
shows that aggregate improvements coexist with heterogeneous changes
within the clinical label set. Pleural Effusion and Cardiomegaly
improve across all three datasets, while Lung Opacity improves on
CheXpert Plus and MIMIC-CXR but declines on IU-XRAY. The displayed
conditions also include regressions in Lung Lesion and Enlarged
Cardiomediastinum on IU-XRAY, Pneumonia on CheXpert Plus, and Fracture
on MIMIC-CXR. Condition-level feedback therefore does not imply
uniform improvement across its target conditions. 

\section{Latent Update: Details and Local Interpretation}
\label{app:adaptation_details}

\noindent\textbf{Effect of reward asymmetry.}
For a fixed image set, write $e_c=e_c^{\mathrm{adapt}}(I)$ and
$W=\sum_c w_c$. The reward can equivalently be expressed as
\begin{equation}
    R_{\mathrm{adapt}}(y,I)
    =C(I)+\frac{1}{W}\sum_c w_c a(e_c)g_c(y),
    \qquad
    a(e)=\begin{cases}4e-2,&e<0.5,\\2e-1,&e\geq0.5,\end{cases}
    \label{eq:reward_assertion_form}
\end{equation}
where $C(I)=W^{-1}\sum_c w_c(1-2e_c)$ is independent of the report.
This follows by subtracting $\tau(0,e)$ from $\tau(1,e)$.
For equally strong support and non-support, asserting the low-support
condition carries twice the magnitude of the benefit of asserting the
high-support condition, before prevalence weighting.
Group centering cancels $C(I)$, leaving these condition-specific
assertion preferences to determine the advantages. Consequently,
the reward's distinction from the final selector lies in its evidence
inputs, weights, and asymmetric coefficients; Neither score models interactions between
conditions or verifies attributes outside the label set.

\noindent\textbf{Report-level optimization.}
For rollouts $y_k\sim\pi_{\theta,z_t}(\cdot\mid I)$, the advantage and
length-normalized log-probability used in the main objective are
\begin{align}
    A_k&=\frac{R_{\mathrm{adapt}}(y_k,I)-\mu_R}{\sigma_R+\epsilon},
    \label{eq:advantage}\\
    \bar\ell_z(y_k\mid I)
    &=\frac{1}{L_k}\sum_{r=1}^{L_k}
      \log\pi_{\theta,z}(y_{k,r}\mid I,y_{k,<r}).
    \label{eq:normalized_logprob}
\end{align}
The sampled tokens, rewards, and advantages are held fixed while
differentiating the objective. In particular, the visual evidence
models and report labeler supply feedback without requiring a
differentiable mapping from report text to reward.
The per-report length normalization is part of the optimization
surrogate; we do not identify it with an unbiased gradient of
unnormalized expected report reward.

\noindent\textbf{Selector-direction regularization.}
Let $h_k$ be the mean-pooled residual state of the generated tokens
in report $y_k$ at the adapted layer, and $s_k$ its score from the
frozen scoring function used by the regularizer. We estimate
\begin{equation}
    \hat s_t=
    \frac{\sum_k(s_k-\bar s)(h_k-\bar h)}
    {\left\|\sum_k(s_k-\bar s)(h_k-\bar h)\right\|_2+\epsilon},
    \qquad
    \mathcal L_\perp(z)=\sum_{j=1}^{m}
    \left(\frac{z_j^\top\hat s_t}{\|z_j\|_2+\epsilon}\right)^2.
    \label{eq:selector_direction}
\end{equation}
Here $\bar s$ and $\bar h$ are rollout-group means and $z_j$ is a row
of the latent matrix. The direction is detached from the gradient
computation during each update. It describes an empirical association
between hidden representations and scores, not the gradient of the
selector with respect to $z$. Since the decoder's mapping from latent
positions to generated-token states is nonlinear, orthogonality in
these coordinates does not imply unchanged selector scores or
statistical independence between adaptation and selection.
The effect of this regularizer must therefore be established by
ablation rather than by a geometric guarantee.

\noindent\textbf{Local analysis of latent adaptation.}
The autoregressive policy factorizes as
$\pi_{\theta,z}(y\mid I)=\prod_r
\pi_{\theta,z}(y_r\mid I,y_{<r})$.
Changing $z$ changes the internal context used to compute these
conditional probabilities even when $\theta$ is fixed.
For a local interpretation, flatten $z$ into a vector and define
$u_t(y)=\nabla_z\bar\ell_z(y\mid I)|_{z=z_t}$.
Consider an illustrative small gradient step on the reward-weighted
term alone, with the current rollout group and its advantages fixed:
\begin{equation}
\begin{aligned}
    \Delta z&=\frac{\eta}{K}\sum_{k=1}^{K}A_k u_t(y_k),\\
    \bar\ell_{z_t+\Delta z}(y\mid I)-\bar\ell_{z_t}(y\mid I)
    &=\frac{\eta}{K}\sum_{k=1}^{K}A_k\,
       u_t(y)^\top u_t(y_k)+O(\eta^2).
\end{aligned}
\label{eq:local_latent_transfer}
\end{equation}
For any fixed report $y$, assume that $\bar\ell_z(y\mid I)$ is twice
continuously differentiable in a neighborhood of $z_t$, with Hessian
operator norm bounded by $M_y$. Taylor's theorem gives the change
$u_t(y)^\top\Delta z+r_y$, where
$|r_y|\leq\tfrac12 M_y\|\Delta z\|_2^2$ for a sufficiently small
step. With the rollout group and advantages fixed,
$\|\Delta z\|_2=O(\eta)$. Substituting the first line therefore yields
the second, which is Equation~\ref{eq:local_latent_effect} in the main
text. This argument applies to any fixed candidate $y$, including
one not sampled in the current group.
The inner products describe shared sensitivity to the latent state:
positive alignment with a positive-advantage rollout contributes an
increase in the candidate's normalized log-probability, while positive
alignment with a negative-advantage rollout contributes a decrease.
Contributions from different rollouts can conflict; no individual
report is guaranteed to improve. For a fixed report length, a change
in mean token log-probability has the same sign as the change in its
sequence log-probability.

This calculation explains how feedback on sampled reports can affect
future candidates through shared conditioning, without explicitly
combining their text. It is a local interpretation, not a derivation
of the full optimizer: the implementation uses AdamW, gradient
clipping, a KL anchor, and the direction regularizer. It establishes
neither monotonic improvement in expected reward nor improvement in
reference-based factuality. Those conclusions require empirical
evidence and depend on the quality of the visual reward.

\noindent\textbf{Scope of the visual signal.}
The reward evaluates assertions over a fixed set of clinical
conditions. Reports with identical condition labels receive the same
reward, even if they differ in laterality, location, severity,
temporal comparison, or wording. Within-group normalization removes
reward components shared by all rollouts, but it does not resolve
these representational limits. When the valid reports all receive
the same reward, the protocol skips the update. Thus the mechanism
depends on both useful rollout variation and informative evidence;
it is not a verifier of every statement in a report.

\clearpage
\raggedbottom
\section{Additional Comparisons and Evaluation}\label{app:additional_results}
G and RF denote GREEN and RadFact-F1 throughout this section.
\subsection{Broader Metrics}\label{app:broader_metrics}
Selection alone obtains $11.02$ RadGraph-F1, compared with $11.01$
for ELA; the table compares the full procedure with greedy Base.
No blinded radiologist study is included.
\begin{table}[H]
\caption{Additional metrics on IU-XRAY with Qwen2.5-VL-3B.}
\label{tab:broader_metrics}
\centering\small
\setlength{\tabcolsep}{4pt}
\renewcommand{\arraystretch}{1.08}
\begin{tabularx}{\linewidth}{>{\raggedright\arraybackslash}Xcc}
\toprule
Metric & Base & ELA \\
\midrule
RadGraph-F1 & 7.78 & 11.01 \\
RadCliQ$^{-1}$ (higher is better) & 48.73 & 50.77 \\
BERTScore (rescaled) & 8.32 & 10.64 \\
BLEU-4 & 0.52 & 0.71 \\
METEOR & 15.23 & 17.06 \\
CheXbert-F1 (5 / 14 conditions)$\dagger$ & 8.22 / 12.70 & 22.43 / 25.79 \\
SembScore$\dagger$ & 22.13 & 30.55 \\
\bottomrule
\end{tabularx}
\par\smallskip\raggedright\footnotesize $\dagger$Reported for transparency only, since our reward uses CheXbert labels.
\end{table}
\subsection{Clinical Error Breakdown}\label{app:clinical_errors}
Table~\ref{tab:clinical_errors} reports GREEN's six error categories
on the 296 IU-XRAY studies.
\subsection{Nine-Setting Controls}\label{app:nine_controls}
\begin{table}[H]
\caption{No-update control versus ELA with the final candidate count and selector unchanged. Scores are G / RF; $\Delta$ is ELA minus no update.}
\label{tab:updates_nine}
\centering\small
\setlength{\tabcolsep}{4pt}
\renewcommand{\arraystretch}{1.08}
\begin{tabularx}{\linewidth}{>{\raggedright\arraybackslash}lXcccc}
\toprule
Dataset & Backbone & No update & ELA & $\Delta$G & $\Delta$RF \\
\midrule
IU-XRAY & Qwen2.5-VL-3B & 42.38 / 59.23 & 45.26 / 65.10 & +2.88 & +5.87 \\
 & Qwen3-VL-4B & 63.82 / 77.95 & 63.47 / 76.79 & $-$0.35 & $-$1.16 \\
 & HuatuoGPT-7B & 26.02 / 9.26 & 22.88 / 10.77 & $-$3.14 & +1.51 \\
\midrule
CheXpert Plus & Qwen2.5-VL-3B & 19.28 / 52.29 & 17.48 / 55.97 & $-$1.80 & +3.68 \\
 & Qwen3-VL-4B & 19.90 / 64.24 & 22.20 / 64.44 & +2.30 & +0.20 \\
 & HuatuoGPT-7B & 14.98 / 41.53 & 17.61 / 45.28 & +2.63 & +3.75 \\
\midrule
MIMIC-CXR & Qwen2.5-VL-3B & 13.04 / 47.89 & 12.79 / 47.90 & $-$0.25 & +0.01 \\
 & Qwen3-VL-4B & 18.06 / 56.58 & 18.10 / 57.96 & +0.04 & +1.38 \\
 & HuatuoGPT-7B & 11.72 / 34.88 & 11.82 / 35.69 & +0.10 & +0.81 \\
\midrule
Mean & & 25.47 / 49.32 & 25.73 / 51.10 & +0.27 & +1.78 \\
\bottomrule
\end{tabularx}
\end{table}
\noindent\textbf{Condition-level breakdown.}
Extra counts asserted conditions absent from the reference, and Missed
counts reference conditions omitted from the report, using the binary
report labels defined in Appendix~\ref{app:protocol}.
Table~\ref{tab:condition_nine} shows selection-only $\rightarrow$ ELA
values per study. Missed findings decrease in all six CheXpert Plus and MIMIC-CXR
settings, and total errors decrease in six of nine settings.
\begin{table}[H]
\caption{Condition-level errors per study. Extra counts assertions absent from the reference; Missed counts reference findings omitted from the report. Values show selection-only $\rightarrow$ ELA.}
\label{tab:condition_nine}
\centering\small
\setlength{\tabcolsep}{4pt}
\renewcommand{\arraystretch}{1.08}
\begin{tabularx}{\linewidth}{>{\raggedright\arraybackslash}lXccc}
\toprule
Dataset & Backbone & Extra & Missed & Total \\
\midrule
IU-XRAY & Qwen2.5-VL-3B & 0.82 $\rightarrow$ 0.74 & 0.54 $\rightarrow$ 0.55 & 1.36 $\rightarrow$ 1.29 \\
 & Qwen3-VL-4B & 0.61 $\rightarrow$ 0.64 & 0.47 $\rightarrow$ 0.47 & 1.08 $\rightarrow$ 1.11 \\
 & HuatuoGPT-7B & 1.59 $\rightarrow$ 1.67 & 0.48 $\rightarrow$ 0.45 & 2.08 $\rightarrow$ 2.12 \\
\midrule
CheXpert Plus & Qwen2.5-VL-3B & 0.14 $\rightarrow$ 0.42 & 2.34 $\rightarrow$ 2.10 & 2.48 $\rightarrow$ 2.52 \\
 & Qwen3-VL-4B & 1.02 $\rightarrow$ 1.02 & 1.62 $\rightarrow$ 1.44 & 2.64 $\rightarrow$ 2.46 \\
 & HuatuoGPT-7B & 0.69 $\rightarrow$ 0.81 & 1.99 $\rightarrow$ 1.74 & 2.68 $\rightarrow$ 2.55 \\
\midrule
MIMIC-CXR & Qwen2.5-VL-3B & 0.79 $\rightarrow$ 0.88 & 2.24 $\rightarrow$ 2.06 & 3.03 $\rightarrow$ 2.94 \\
 & Qwen3-VL-4B & 1.61 $\rightarrow$ 1.60 & 1.51 $\rightarrow$ 1.42 & 3.12 $\rightarrow$ 3.02 \\
 & HuatuoGPT-7B & 1.47 $\rightarrow$ 1.45 & 1.87 $\rightarrow$ 1.77 & 3.34 $\rightarrow$ 3.22 \\
\bottomrule
\end{tabularx}
\end{table}
\subsection{Generation Budget and Evidence Sources}\label{app:budget_evidence}
\noindent\textbf{Measured inference cost.} The N=32 comparison concerns final-pool size; the no-update control in Table~\ref{tab:component_analysis} isolates latent updates within the same rollout and evaluation schedule. Costs in Table~\ref{tab:inference_cost} average 20 IU-XRAY studies with Qwen2.5-VL-3B on one A800-80G with FlashAttention-2. Time and tokens are per study; memory is peak usage. ``No update'' in Tables~\ref{tab:component_analysis} and~\ref{tab:inference_cost} keeps the T=6, K=8 rollout schedule and checkpoint evaluations with z=0; ``Select (N=8)'' generates only the eight final candidates.
\noindent\textbf{Generation-budget comparisons.} The fixed-policy N=64 pool reaches 40.79 / 60.10, below ELA's 45.26 / 65.10. The final-pool token count is estimated at approximately 10,000 by scaling the 1,248 tokens measured for Select (N=8) by 64/8; ELA's measured count is 9,828. This estimate covers the 64 final candidates only, excluding the rollout and checkpoint decodes retained by the no-update control in Table~\ref{tab:component_analysis}. It is not a measured total pipeline cost or a wall-time-matched comparison. Table~\ref{tab:larger_pool} reports the larger-pool results. T=4 and K=4 reaches 45.12 G / 62.17 RF using one third of the default adaptation rollouts. Table~\ref{tab:budget_sweep} lists all evaluated settings.
\begin{table}[H]
\caption{Final-pool size comparisons. Changes are relative to N=8 within each method.}
\label{tab:larger_pool}
\centering\small
\setlength{\tabcolsep}{4pt}
\renewcommand{\arraystretch}{1.08}
\begin{tabularx}{\linewidth}{>{\raggedright\arraybackslash}Xccc}
\toprule
Method & G & RF & $\Delta$G / $\Delta$RF \\
\midrule
No update (N=8) & 42.38 & 59.23 & -- \\
Fixed policy (N=64) & 40.79 & 60.10 & -1.59 / +0.87 \\
ELA (N=8) & 45.26 & 65.10 & -- \\
ELA (N=32) & 44.60 & 64.30 & -0.66 / -0.80 \\
\bottomrule
\end{tabularx}
\par\smallskip\raggedright\footnotesize The N=8 no-update row follows Table~\ref{tab:component_analysis}. The N=64 row denotes the fixed-policy pool; its approximately 10,000-token estimate covers final candidates only and is not a measured total pipeline cost. ELA uses 9,828 measured tokens; wall time is not matched.
\end{table}
\noindent\textbf{Evidence-model dependence and accuracy.} Adaptation also helps without sharing CheXagent between the two stages. Table~\ref{tab:evidence_models} reports the ablations on IU-XRAY with Qwen2.5-VL-3B. TorchXRayVision-only adaptation with a BiomedCLIP-only selector reaches 37.36 / 54.46, compared with 32.00 / 45.75 for selection alone. CheXagent nevertheless contributes substantially: on the same rerun pool, removing it from selection lowers the scores from 43.40 / 60.58 to 38.16 / 54.33. The table footnote identifies this pairing.

\begin{table}[H]
\caption{Inference cost on one A800-80G with FlashAttention-2, averaged over 20 IU-XRAY studies with Qwen2.5-VL-3B. Time and tokens are per study; VRAM is peak usage.}
\label{tab:inference_cost}
\centering\small
\setlength{\tabcolsep}{4pt}
\renewcommand{\arraystretch}{1.08}
\begin{tabularx}{\linewidth}{>{\raggedright\arraybackslash}Xccc}
\toprule
Method & Time (s) & VRAM (GiB) & Tokens \\
\midrule
Greedy & 5.6 & 7.4 & 159 \\
Select (N=8) & 44.5 & 7.6 & 1,248 \\
No update & 122.5 & 10.3 & 10,242 \\
ELA & 141.2 & 10.3 & 9,828 \\
\bottomrule
\end{tabularx}
\end{table}

CX, XRV, and BM denote CheXagent, TorchXRayVision, and BiomedCLIP. Against reference-derived labels, CX has macro AUROC / ECE of 0.82 / 0.26, compared with 0.63 / 0.34 for XRV and 0.64 / 0.32 for BM. These results measure evidence-source dependence; calibration was not manipulated separately, and removing CX does not exclude correlated errors.
\begin{table}[H]
\caption{Evidence-source ablations on IU-XRAY with Qwen2.5-VL-3B. CX, XRV, and BM denote CheXagent, TorchXRayVision, and BiomedCLIP.}
\label{tab:evidence_models}
\centering\small
\setlength{\tabcolsep}{4pt}
\renewcommand{\arraystretch}{1.08}
\begin{tabularx}{\linewidth}{>{\raggedright\arraybackslash}Xcc}
\toprule
Reward & Selector & G / RF \\
\midrule
CX+XRV & BM+CX & 45.26 / 65.10 \\
XRV & BM+CX & 39.60 / 56.66 \\
CX+XRV & BM & 38.16 / 54.33* \\
XRV & BM & 37.36 / 54.46 \\
None & BM+CX & 40.02 / 56.26 \\
None & BM & 32.00 / 45.75 \\
\bottomrule
\end{tabularx}
\par\smallskip\raggedright\footnotesize *Re-selected on a re-run pool of the default configuration whose original selection scores 43.40 / 60.58. Selection-only rows use the N = 8 pool without the 48 rollouts.
\end{table}
\subsection{Prompt and Optimizer Comparisons}\label{app:ltpo_comparisons}
We compare the approaches on the same 296 IU-XRAY studies. LTPO uses its Table 7 configuration: eight latent tokens, 20 steps, top-k 10, $\sigma$=5, decay 0.9, and learning rate 5e-3. The evidence-guided variant decodes one report per perturbation, scales the learning rate by 30, and assigns degenerate outputs reward zero. ELA uses two early-layer latent vectors, whereas the LTPO-style procedure uses eight input latent tokens; the prompt comparisons evaluate these implemented parameterizations. Conf. denotes model confidence and Image denotes external image evidence; G and RF denote GREEN and RadFact-F1.
\begin{table}[H]
\caption{Comparison with LTPO on 296 IU-XRAY studies.}
\label{tab:ltpo_results}
\centering\small
\setlength{\tabcolsep}{4pt}
\renewcommand{\arraystretch}{1.08}
\begin{tabularx}{\linewidth}{>{\raggedright\arraybackslash}Xcccc}
\toprule
Method & Feedback & Output & G & RF \\
\midrule
Greedy & --- & Single & 24.54 & 36.45 \\
Prompt only & --- & Single & 35.85 & 46.04 \\
LTPO & Conf. & Single & 38.28 & 49.60 \\
LTPO (scaled $\sigma$) & Conf. & Single & 34.76 & 46.18 \\
LTPO + evidence & Image & Single & 46.02 & 60.77 \\
ELA (update only) & Image & Single & 40.61 & 57.05 \\
ELA & Image & Pool + select & 45.26 & 65.10 \\
\bottomrule
\end{tabularx}
\par\smallskip\raggedright\footnotesize Conf. denotes model confidence and Image denotes external image evidence.
\end{table}
\begin{table}[H]
\centering\small
\caption{Prompt and update controls with the selector held fixed. Scores are GREEN / RadFact-F1.}\label{tab:prompt_controls}
\begin{tabularx}{\linewidth}{Xcc}\toprule
Update & ELA's prompt & LTPO's prompt\\\midrule
No update & 42.38 / 59.23 & 51.69 / 71.24\\
ELA update & 45.26 / 65.10 & 49.50 / 69.43\\
LTPO-style update & 41.84 / 59.47 & 51.30 / 73.20\\\bottomrule
\end{tabularx}\end{table}
For direct conditioning, listing all 13 condition probabilities gives 3.28 G / 11.65 RF, and listing supported findings gives 14.45 / 28.82, versus 24.54 / 36.45 for the original greedy prompt. ELA instead scores sampled clinical statements against the evidence to guide subsequent reports.
\subsection{Study-Level Analysis and Fixed-Evidence Reward Ablation}\label{app:study_reward}
\noindent\textbf{Candidate-content audit.}
At $N=32$, each recovered finding appears in $2.7$ candidates on
average, and $26$ of the $64$ recovered findings appear only once.
Only $12$ have a candidate free of other unsupported assertions.
Among nine studies with multiple recovered findings, one has a
candidate containing all of them, and none does so without an
unsupported assertion. On the $N=8$ IU-XRAY pools, mean candidate
GREEN increases from $22.46$ to $27.57$ after adaptation, and oracle
best-in-pool GREEN increases from $59.42$ to $63.28$.

\noindent\textbf{Study-level analysis.}
The retrospective groups in Table~\ref{tab:initial_mismatch} count
assertions in the initial greedy report that are absent from the
reference; $\Delta$ is ELA minus selection-only. The group with
multiple reference-discordant assertions has the largest gains,
while both metrics decrease in the group with none.
An additional grouping using image evidence gives pooled differences
across the nine settings of $+0.77$ GREEN / $+2.21$ RadFact-F1 for
studies with at least two evidence-unsupported assertions, versus
$-0.53$ / $+0.21$ for those with none.
\begin{table}[H]
\caption{Reward formulation and $\mathcal L_\perp$ with CheXagent-only evidence held fixed. Scores are GREEN / RadFact-F1.}
\label{tab:fixed_reward}
\centering\small
\setlength{\tabcolsep}{4pt}
\renewcommand{\arraystretch}{1.08}
\begin{tabularx}{\linewidth}{>{\raggedright\arraybackslash}Xcc}
\toprule
Reward & Without $\mathcal L_\perp$ & With $\mathcal L_\perp$ \\
\midrule
Symmetric & 38.26 / 53.23 & 38.65 / 54.15 \\
Asymmetric & 42.77 / 59.31 & 43.09 / 60.35 \\
\bottomrule
\end{tabularx}
\end{table}

\end{document}